%% file: main.tex
\pdfoutput=1
\PassOptionsToPackage{dvipsnames,table}{xcolor}
\documentclass[]{fairmeta}

\makeatletter
\DeclareRobustCommand\onedot{\futurelet\@let@token\@onedot}
\def\@onedot{\ifx\@let@token.\else.\null\fi\xspace}
\def\eg{\emph{e.g}\onedot} 
\def\ie{\emph{i.e}\onedot}

\makeatother
\makeatletter
\newcommand{\suppfrontmatter}{%
  \clearpage
  \pdfbookmark[0]{Appendix}{appendix}%
  \ifdefined\crefalias\crefalias{section}{appendix}\crefalias{subsection}{appendix}\fi
  {\huge\sffamily Appendix\par}%
  \vspace{1.2em}%
  \addtocontents{toc}{\protect\setcounter{tocdepth}{2}}%
  \@starttoc{toc}%
  \vspace{1.2em}%
  \AtBeginEnvironment{table}{\let\footnotesize\small}%
  \AtBeginEnvironment{tabular}{\setlength{\tabcolsep}{6pt}}}
\makeatother
\newcommand{\suppintroend}{\clearpage}

\newcommand{\rolloutfigwidth}{0.65\linewidth}
\newcommand{\suppanchorwidth}{0.65\linewidth}

\input{preamble}

\usepackage{xspace}
\usepackage{environ}

\AtBeginDocument{\let\cite\citep}
\hypersetup{
  pdftitle={Drift-WAM: Tailoring Video and Action Objectives for One-Step World-Action Models},
  pdfauthor={Juil Koo, Jia-Wei Liu, Fu-Jen Chu, Shengyi Qian, Minhyuk Sung, Zhaoen Su}}
\DeclareFontShape{T1}{optimistic}{b}{it}{<-> s * [0.88] assets/optimistic}{}
\titleformat*{\paragraph}{\normalsize\sffamily\bfseries}

\makeatletter
\renewenvironment{table}[1][]{\@float{table}[!tbp]}{\end@float}
\renewenvironment{table*}[1][]{\@float{table}[!tbp]}{\end@float}
\renewenvironment{figure*}[1][]{\@float{figure}[!tbp]}{\end@float}
\makeatother

\newcommand{\liberowidthA}{\linewidth}
\newcommand{\liberowidthB}{\linewidth}
\newcommand{\liberosep}{\par\vspace{1.2em}}
\newcommand{\libfont}{\small}
\newcommand{\libtabsepA}{9.4pt}
\newcommand{\libtabsepB}{4pt}
\newcommand{\ablopen}{\begin{minipage}[t]{0.515\linewidth}\centering}
\newcommand{\ablmid}{\end{minipage}\hfill\begin{minipage}[t]{0.455\linewidth}\centering\footnotesize\setlength{\tabcolsep}{4.58pt}\renewcommand{\arraystretch}{1.05}}
\newcommand{\ablclose}{\end{minipage}}
\newcommand{\geomvspace}{}
\newcommand{\geomtabwidth}{\linewidth}
\newsavebox{\methodfigbox}
\AtBeginDocument{\sbox{\methodfigbox}{\includegraphics{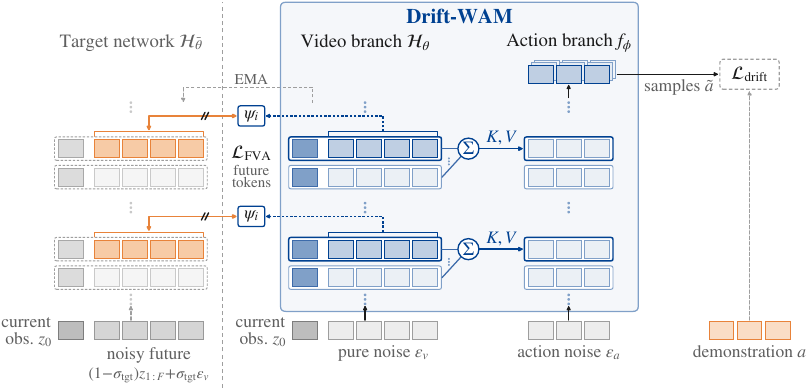}}}
\newcommand{\methodfigwidth}{\wd\methodfigbox}
\newcommand{\robotwintabsep}{5.6pt}

\crefname{section}{Sec.}{Secs.}
\crefname{figure}{Fig.}{Figs.}
\crefname{table}{Tab.}{Tabs.}
\crefname{equation}{Eq.}{Eqs.}
\crefname{appendix}{Appendix}{Appendices}

\let\fairabstract\abstract
\RenewEnviron{abstract}{\global\let\metaabstractbody\BODY}

\title{Drift-WAM: Tailoring Video and Action Objectives for One-Step World-Action Models}

\author[1,2,*]{Juil Koo}
\author[1]{Jia-Wei Liu}
\author[1]{Fu-Jen Chu}
\author[3]{Shengyi Qian}
\author[2]{Minhyuk Sung}
\author[1]{Zhaoen Su}
\affiliation[1]{Meta}
\affiliation[2]{KAIST}
\affiliation[3]{Meta FAIR}
\contribution[*]{Work done during an internship at Meta}
\date{December 18, 2026}
\correspondence{Juil Koo at \email{63days@kaist.ac.kr}}
\metadata[Project Page]{\url{https://63days.github.io/drift-wam}}

\input{sec/0_abstract}
\fairabstract{\metaabstractbody}

\begin{document}
\maketitle
\addtocontents{toc}{\protect\setcounter{tocdepth}{-1}}
\input{sec/0_teaser}
\input{sec/1_intro}
\input{sec/2_related_work}
\input{sec/3_method}
\input{sec/4_results}
\input{sec/5_conclusion}

\bibliography{main}

\clearpage
\appendix
\input{sec/X_suppl}

\end{document}

%% file: preamble.tex
\usepackage[utf8]{inputenc}
\usepackage[T1]{fontenc}
\usepackage{amsfonts}
\usepackage{amsthm}
\usepackage{mathtools}
\usepackage{xfrac}
\usepackage{nicefrac}
\usepackage{bm}
\usepackage{array}
\usepackage{tabularx}
\usepackage{multirow}
\usepackage{colortbl}
\usepackage{longtable}
\usepackage{supertabular}
\usepackage{tabu}
\usepackage{threeparttable}
\usepackage{changepage}
\usepackage{multicol}
\usepackage{wrapfig}
\usepackage{soul}
\usepackage{pifont}
\usepackage{catchfile}
\usepackage[group-separator={,}]{siunitx}
\usepackage{algorithm}
\IfFileExists{algpseudocode.sty}{\usepackage{algpseudocode}}{}
\IfFileExists{dsfont.sty}{\usepackage{dsfont}}{}
\IfFileExists{makecell.sty}{\usepackage{makecell}}{}

\definecolor{our_color}{RGB}{0,65,145}
\providecommand{\OC}[1]{\textcolor{our_color}{#1}}%

\newcommand{\ours}{Drift-WAM\xspace}
\newcommand{\fa}{Future Video Alignment\xspace}

\newcommand{\fashort}{FVA\xspace}

\newcolumntype{Y}{>{\centering\arraybackslash}X}

%% file: sec/0_abstract.tex
\begin{abstract}
We introduce \textbf{\ours}, a method for training one-step world-action models (WAMs) without a pretrained multi-step teacher.
Recent efficient WAMs compute video features in a single pass, but iterative action sampling still dominates latency, and sampling actions in one step lowers the success rate on RoboTwin 2.0 from $93.1\%$ to $68.9\%$.
We address this drop by tailoring each branch's objective to its role in one-step control.
For the video branch, we find that action prediction depends on how much of the future its single-pass features capture rather than on the quality of the generated video, and propose \fa{} (\fashort), which aligns these features with those computed from the ground-truth future.
For the action branch, a drifting loss applied separately to each action component samples from a multimodal action distribution in one step.
\ours outperforms prior one-step WAMs on RoboTwin 2.0, LIBERO, and LIBERO-Plus and achieves the highest average success rate across four real-robot tasks, reaching $92.6\%$ on RoboTwin 2.0 at $45.5\,\mathrm{ms}$ per action chunk, $3.9\times$ faster than its ten-step base model.

\end{abstract}

%% file: sec/0_teaser.tex
\begin{center}
\centering
\includegraphics[width=\textwidth]{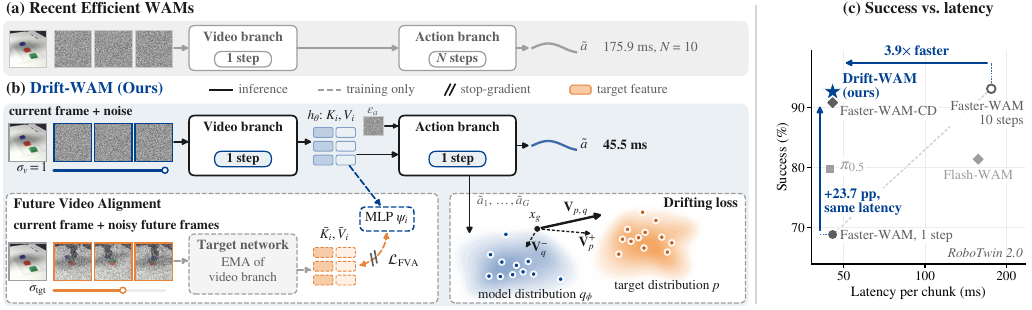}%
\captionof{figure}{\textbf{One-step control with a world-action model.} (a)~Recent efficient WAMs~\cite{fasterwam,ma2026dit4dit} evaluate the video branch once and the action branch $N$ times per action chunk. (b)~\ours evaluates each branch once and trains both for their roles: the video branch with \fa and the action branch with a drifting loss. (c)~Success on RoboTwin 2.0~\cite{chen2025robotwin2} versus latency per action chunk.}
\label{fig:teaser}
\end{center}
\vspace{0.5em}

%% file: sec/1_intro.tex
\section{Introduction}
\label{sec:intro}
\begin{figure*}[t]
\centering
\includegraphics[width=\textwidth]{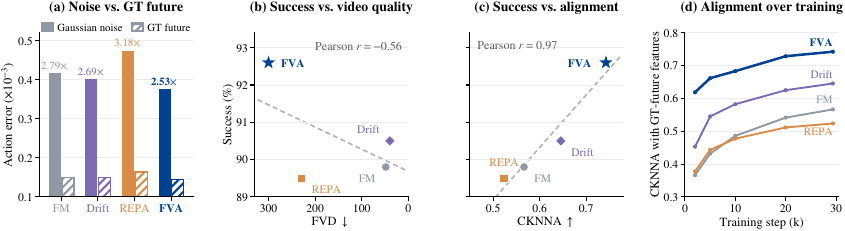}%
\caption{
\textbf{Analysis of video training objectives on RoboTwin 2.0~\cite{chen2025robotwin2}.}
(a) One-step action error with Gaussian noise as the future video input (solid bars), as at inference, or partially noised ground-truth future observations (hatched bars). Numbers are relative to the ground-truth-future error of FM.
(b, c) Task success versus FVD~\cite{unterthiner2018fvd} and CKNNA~\cite{huh2024platonic}, respectively.
(d) CKNNA~\cite{huh2024platonic} over training.
Action error, FVD~\cite{unterthiner2018fvd}, and CKNNA~\cite{huh2024platonic} are measured on the same 400 samples from held-out episodes, and CKNNA compares the video features obtained with the two future inputs of (a).
All models train the action branch with the same drifting loss.
FM~\cite{lipman2023flow}: flow matching; REPA~\cite{yu2025representation}: alignment with DINOv2~\cite{oquab2024dinov2} features; Drift~\cite{deng2026drifting}: drifting loss; \fashort: \fa.
}
\label{fig:oracle}
\end{figure*}

World-action models (WAMs)~\cite{li2025uva,zhu2025uwm,kim2026cosmospolicy,ye2026dreamzero} combine future video prediction with action generation, offering an alternative to vision-language-action models (VLAs)~\cite{brohan2023rt2,kim2024openvla,black2025pi0} for general-purpose robot control.
They model how environments evolve, building on video models trained on abundant in-the-wild videos, to guide action generation.
Recent WAMs~\cite{ye2026dreamzero,li2026lingbotva,yuan2026fastwam,fasterwam} train video and action prediction with flow matching~\cite{lipman2023flow}.
However, jointly sampling future videos and actions over multiple steps~\cite{ye2026dreamzero,li2026lingbotva} requires repeated model evaluations, limiting responsiveness in closed-loop control.

Existing acceleration methods follow two paradigms.
The first reduces video computation while retaining iterative action sampling, either by skipping future video generation at inference~\cite{yuan2026fastwam} or by using the video branch solely for single-pass feature extraction~\cite{fasterwam,ma2026dit4dit}, as illustrated in \cref{fig:teaser}(a). Iterative action sampling then dominates latency.
With a single video pass, for instance, Faster-WAM~\cite{fasterwam} takes 175.9\,ms to generate an action chunk with ten action sampling steps and 45.5\,ms with one, as shown in \cref{fig:teaser}(c).
Simply sampling actions in one step, however, lowers its success rate on RoboTwin 2.0~\cite{chen2025robotwin2} from $93.1\%$ to $68.9\%$.
The second paradigm addresses this drop with few-step distillation~\cite{song2023consistency,yin2024onestep} for both branches~\cite{akbari2026flashwam,huang2026streamingwam}, but requires a pretrained multi-step teacher and a separate distillation stage.

We propose \ours, a method for training both branches of a WAM directly for one-step control without a pretrained multi-step teacher or a separate distillation stage.
We train the video branch with \emph{\fa} (\fashort) to capture future information in a single pass and the action branch with a drifting loss~\cite{deng2026drifting} to sample action trajectories in one step conditioned on these features, as illustrated in \cref{fig:teaser}(b).

While the action branch has a clear target, the demonstrated actions, what the video branch should learn for action prediction is less obvious.
It is known that access to future observations makes action decoding substantially easier~\cite{pai2025mimicvideo, baker2022vpt}.
With a single video pass, however, the action branch must obtain this information from the single-pass features, which are computed with Gaussian noise in place of the future video tokens.
\cref{fig:oracle}(a) shows that these features fall short: replacing the noise with the ground-truth future substantially reduces action error under every video training objective.
A natural remedy would be to generate a more faithful future, yet video generation supervises the single-pass features only indirectly.
Across the video objectives in \cref{fig:oracle}(b), task success shows no clear relationship with the quality of the generated video, measured by FVD~\cite{unterthiner2018fvd}.
What matters instead is how much of the future the single-pass features capture.
As shown in \cref{fig:oracle}(c), success increases with their similarity to features computed from ground-truth future observations, measured by CKNNA~\cite{huh2024platonic}.
In \cref{sec:supp_error_alignment}, we show that the one-step action error likewise decreases as this similarity increases and shows no clear relationship with the quality of the generated video.

With \fashort, we therefore supervise the features used for action prediction directly.
During training, the video branch computes its features as at inference, and we align them with targets extracted from ground-truth future observations.
\cref{fig:oracle}(d) shows that the similarity of \cref{fig:oracle}(c) increases over training under every objective: future information emerges in the single-pass features implicitly during WAM training.
\fashort supervises it explicitly and reaches the highest similarity throughout training.

Given the single-pass video features, the action branch must sample from a multimodal action distribution in one step.
Flow matching learns a velocity field for multi-step integration, while single-step regression can average across modes~\cite{chi2023diffusion,rana2025imle}. We therefore adopt a drifting loss~\cite{deng2026drifting} for one-step generative modeling of actions, matching the model's output distribution to that of demonstrated actions.
Since action components such as continuous joint angles and binary gripper commands differ in their statistical properties, we compute this loss separately for each component, so that deviations in one component do not affect the attraction and repulsion of the others.
This further improves one-step control compared with computing the loss over the full action chunk.

Our contributions are as follows:
\begin{itemize}
    \item We introduce \ours, a direct training recipe for one-step WAMs that requires neither a pretrained multi-step teacher nor a separate distillation stage.
    \item We find that action prediction improves with future information in the single-pass video features, not with generated video quality, and tailor each branch's objective: \fashort for learning such features and drifting for one-step action distribution modeling.
    \item \ours achieves the highest success rates among the compared one-step WAMs across diverse benchmarks and real-robot experiments, including $92.6\%$ on RoboTwin 2.0~\cite{chen2025robotwin2} at 45.5\,ms per action chunk, as shown in \cref{fig:teaser}(c).
\end{itemize}

%% file: sec/2_related_work.tex
\section{Related Work}
\label{sec:related_work}

\subsection{World-Action Models}
Vision-language-action models (VLAs)~\cite{brohan2023rt2,kim2024openvla,black2025pi0} inherit semantic priors from vision-language pretraining but typically do not explicitly model physical dynamics.
Many world-action models (WAMs)~\cite{li2025uva,zhu2025uwm,kim2026cosmospolicy,ye2026dreamzero,li2026lingbotva} couple action learning with future video prediction.
This allows policies to draw on physical dynamics learned from abundant in-the-wild video without requiring robot action labels for that footage~\cite{zhu2025uwm,pai2025mimicvideo}.
At inference time, however, iteratively sampling future video with a large backbone incurs substantial latency.

Recent WAMs reduce video computation by omitting future prediction at inference~\cite{yuan2026fastwam} or by extracting future video features in a single pass to guide action generation~\cite{pai2025mimicvideo,ma2026dit4dit,fasterwam,an2026navawam,zhang2026prowam}. Yet, both cases still sample actions over multiple steps, which dominates inference latency. DreamZero~\cite{ye2026dreamzero} likewise reports only a marginal speedup from action-only generation, attributing latency primarily to the number of sampling steps. In contrast, \ours runs both the video and action branches once each, eliminating the remaining latency bottleneck of WAMs.

\subsection{Few-Step Generative Models for Robot Control}
Recent work in robot learning uses diffusion~\cite{chi2023diffusion} and flow matching~\cite{black2025pi0} to model multimodal action distributions from demonstrations.
However, this line of work requires repeated network evaluations to sample actions, motivating policies that generate actions in one or a few steps.
Visuomotor policies have achieved this acceleration through few-step distillation~\cite{prasad2024consistency,wang2025onestep} or direct training for few-step inference~\cite{zhang2025flowpolicy,rana2025imle}.
WAMs likewise reduce inference latency through few-step distillation~\cite{akbari2026flashwam,huang2026streamingwam}, modified noise schedules~\cite{ye2026dreamzero}, or lightweight action decoders~\cite{li2026lightwam}. In contrast to recent efforts to accelerate WAMs, we propose a direct training recipe for one-step control in WAMs without a pretrained multi-step teacher.

A recent class of generative models called \emph{drifting models}~\cite{deng2026drifting} learns to map noise to samples in a single step. These models have also been used for a range of purposes in robot learning, including policy optimization~\cite{koo2026driftingfield, yang2026idp} and one-step VLAs~\cite{driftingvla2026}. In addition, DriftWorld~\cite{lu2026driftworld} uses drifting models to predict the future video outcomes of actions, enabling inference-time action search and offline policy evaluation.
In this paper, we also adopt drifting models for one-step control in WAMs. However, our WAM must learn predictive video features that guide action generation, a challenge that neither an action-only VLA nor a standalone world model faces.
We therefore reserve the drifting loss only for the action branch, where the goal is to model a distribution in one step, and introduce a new feature alignment loss for the video branch.

\subsection{Learning Video Representations for Action Prediction}
Building on video prediction~\cite{hu2025vpp}, recent WAMs shape the features used for action prediction through auxiliary tasks such as denoising multiple future video chunks~\cite{xu2026nextforcing} or predicting 3D geometry~\cite{ma2026geosemwam,yan2026flexpi}, point trajectories~\cite{yang2026mtwam,hu2026tracewam}, affordance maps~\cite{you2026affordancewam}, and tactile deformations~\cite{tian2026vtwam}.
Another line of work supervises intermediate policy features more explicitly by aligning them with targets from pretrained visual encoders~\cite{zheng2025flare,qiu2026agra,yan2026svam} or a latent-action model~\cite{huang2026forewam}.
Feature alignment targets can also come from the model itself, as in generative models that use their own features at lower noise levels as targets~\cite{jiang2026sra,selfflow2026}.
For one-step control, our \fashort uses the video branch's own representations of observed future videos to supervise the single-pass features that guide action generation.
Concurrent work FRED~\cite{jang2026fred} also uses future-conditioned feature targets but retains a multi-step action branch. In contrast, we study fully one-step WAMs by pairing \fashort for the video branch with a drifting loss for the action branch, giving each branch an objective tailored to one-step inference.

%% file: sec/3_method.tex
\section{Preliminaries}
\label{sec:prelim}

Following recent WAMs~\cite{ye2026dreamzero,li2026lingbotva,yuan2026fastwam,fasterwam}, \ours retains the flow parameterization in both its video and action branches. Below, we briefly review flow models~\cite{lipman2023flow} and drifting models~\cite{deng2026drifting} to set up our formulation for training one-step WAMs.

\paragraph{Flow models.}
Flow models~\cite{lipman2023flow} learn to predict the velocity $\epsilon-y$ along the interpolation
\begin{equation}
    y^{\sigma}=(1-\sigma)\,y+\sigma\,\epsilon,\qquad \epsilon\sim\mathcal{N}(0,I),
    \label{eq:interpolation}
\end{equation}
between a clean sample $y$ at $\sigma=0$ and Gaussian noise at the maximal noise level $\sigma=1$.
At inference, they transport noise to data by integrating the predicted velocity from $\sigma=1$ to $\sigma=0$, typically over many steps.

\paragraph{Drifting models.}
Drifting models~\cite{deng2026drifting} instead carry out this transport during training: a single-pass map $f$ is trained so that its model distribution $q$, the pushforward of $\mathcal{N}(0,I)$ under $f$, matches a data distribution $p$, and a single forward pass generates a sample at inference.
The core of drifting models is the \emph{drifting field} $\mathbf{V}_{p,q}=\mathbf{V}^{+}_{p}-\mathbf{V}^{-}_{q}$, which comprises an attraction term $\mathbf{V}^{+}_{p}$ and a repulsion term $\mathbf{V}^{-}_{q}$, both constructed via kernel mean shift:
\begin{equation}
    \begin{aligned}
        \mathbf{V}^{+}_{p}(x)&=\frac{1}{Z_p}\,\mathbb{E}_{y^{+}\sim p}\bigl[k(x,y^{+})(y^{+}-x)\bigr],\\
        \mathbf{V}^{-}_{q}(x)&=\frac{1}{Z_q}\,\mathbb{E}_{y^{-}\sim q}\bigl[k(x,y^{-})(y^{-}-x)\bigr],
    \end{aligned}
    \label{eq:drift_orig_field}
\end{equation}
where $y^{+}\sim p$ and $y^{-}\sim q$ are positive and negative samples, $Z_p(x)=\mathbb{E}_{y^{+}\sim p}[k(x,y^{+})]$ and $Z_q(x)=\mathbb{E}_{y^{-}\sim q}[k(x,y^{-})]$ normalize the kernel weights, and $k$ is a similarity kernel with temperature $\tau$, \eg, $k(x,y)=\exp(-{\|x-y\|}/\tau)$.
Intuitively, the attraction term pulls generated samples toward nearby data, while the repulsion term pushes them away from one another to prevent mode collapse.
By construction, the field is anti-symmetric, $\mathbf{V}_{p,q}=-\mathbf{V}_{q,p}$, so it vanishes when $q=p$; conversely, under mild conditions on the kernel, $\mathbf{V}_{p,q}\approx0$ implies $q\approx p$~\cite{deng2026drifting}.
Drifting models are thus trained toward $\mathbf{V}_{p,q}=0$ by fixed-point regression onto stop-gradient drifted targets:
\begin{equation}
    \mathbb{E}_{\epsilon}\bigl[\|x-\operatorname{sg}(x+\mathbf{V}_{p,q}(x))\|_2^2\bigr],\quad x=f(\epsilon),
    \label{eq:drift_orig}
\end{equation}
where $\operatorname{sg}$ denotes stop-gradient.

\section{Drift-WAM: Training Objectives for One-Step WAMs}
\label{sec:method}

We train \ours{} to sample an action chunk with one forward pass through each of its video and action branches, as formulated in \cref{sec:method_prelim} and illustrated in \cref{fig:teaser}(b).
At inference, the video branch contributes to action prediction only through its intermediate features. In \cref{sec:method_selfflow}, we therefore introduce \fashort{}, which trains the video branch to predict from the current observation the features it would produce with access to the demonstrated future.
The action branch, in turn, must use these features to sample all components of an action chunk jointly in one step.
In \cref{sec:method_drift}, we tailor the drifting objective to this task by comparing sampled and demonstrated trajectories separately for each action component over the full chunk.

\subsection{Problem Formulation}
\label{sec:method_prelim}

\providecommand{\methodfigwidth}{\columnwidth}
\begin{figure}[t]
\centering
\includegraphics[width=\methodfigwidth]{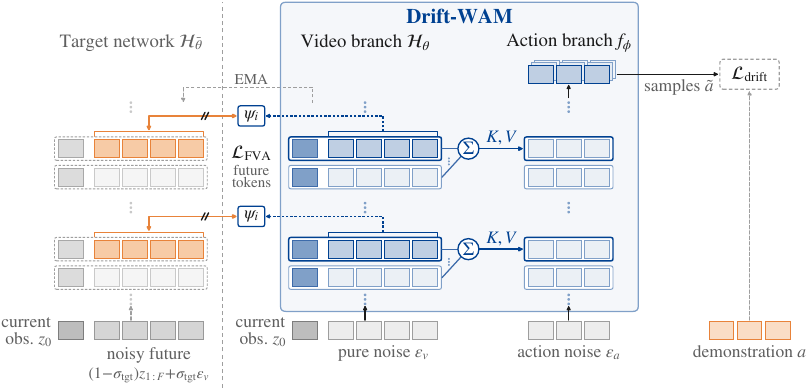}%
\caption{\textbf{Video conditioning and training objectives.} Rows are transformer blocks drawn with their tokens. As in Faster-WAM~\cite{fasterwam}, every fourth action block also attends to a learned average of the last four video blocks' keys and values, whereas video tokens never attend to action tokens. At selected blocks, \fashort aligns future-token keys and values with those the EMA target network extracts from partially noised future frames. Dashed: training only.}
\label{fig:method}
\end{figure}

Let $\mathcal{D}$ be a dataset of demonstrations from which we sample windows $(o_{0:T},c,a_{1:H})$.
The RGB sequence $o_{0:T}$ comprises the current observation $o_0$ and $T$ future observations $o_{1:T}$.
The context $c=(\ell,s)$ consists of a language instruction $\ell$ and an optional proprioceptive state $s$.
The demonstrated action chunk $a\equiv a_{1:H}\in\mathbb{R}^{H\times D}$ contains $H$ consecutive $D$-dimensional actions.
At inference, the policy samples an action chunk given only $(o_0,c)$.

Following recent WAMs~\cite{hu2025vpp,pai2025mimicvideo,jang2026fred}, we retain the architecture of a pretrained video diffusion transformer (DiT)~\cite{peebles2023scalable} as the video branch and use a separate action branch to decode actions from intermediate video features.
We couple the two branches in a video--action mixture of transformers~\cite{yuan2026fastwam,fasterwam}, as shown in \cref{fig:method}.
A frozen video VAE encoder maps $o_{0:T}$ to $z_{0:F}$, where $z_0$ encodes the current observation and $z_{1:F}$ are the $F$ future latent frames obtained by temporal compression.
Given the clean current latent $z_0$ and context $c$, the video branch processes the future latents at noise level $\sigma_v$,
\[
    z_{1:F}^{\sigma_v}
    = (1-\sigma_v)z_{1:F}+\sigma_v\epsilon_v,
    \qquad \epsilon_v\sim\mathcal{N}(0,I),
\]
following \cref{eq:interpolation}.
We denote the resulting intermediate features by
$h_\theta^{\sigma_v}=\mathcal{H}_\theta(z_{1:F}^{\sigma_v},\sigma_v;\,z_0,c)$.
These features consist of the video keys and values read by the action branch.
Since video tokens do not attend to action tokens, we compute these keys and values once and cache them for action generation.

At inference, we fill the future latent slots with Gaussian noise, $z_{1:F}^{1}=\epsilon_v$~\cite{fasterwam,jang2026fred}.
One evaluation of the video branch yields the \emph{single-pass features} $h_\theta\equiv h_\theta^1$.
Conditioned on $h_\theta$ and $c$, the action branch maps Gaussian action noise directly to an action chunk:
\begin{equation}
    \begin{aligned}
        h_\theta
        &= \mathcal{H}_\theta(z_{1:F}^{1},1;\,z_0,c), \\
        \tilde a
        &= f_\phi(\epsilon_a;\,h_\theta,c),
        \qquad \epsilon_a\sim\mathcal{N}(0,I).
    \end{aligned}
    \label{eq:one_step}
\end{equation}
We denote the action distribution induced by $f_\phi$ by $q_\phi(\cdot | h_\theta,c)$.

\subsection{Future Video Alignment for Control}
\label{sec:method_selfflow}
At single-step inference, the action branch reads only the single-pass features $h_\theta$, computed at the pure-noise endpoint $\sigma_v=1$, and not the output of the video branch.
Video flow matching supervises the final velocity prediction across sampled noise levels and thus trains $h_\theta$ only indirectly.
With \fashort, we train $h_\theta$ directly to predict what the video branch would represent if it had access to the demonstrated future.

We refer to the video branch being trained as the online network and construct targets with an exponential moving average (EMA) of it, the target network, with parameters $\bar\theta$.
For each training window, the online network computes $h_\theta$ from Gaussian future slots exactly as in \cref{eq:one_step}.
The target network receives the same $z_0$ and $c$, but its future slots contain the demonstrated future at a sampled intermediate noise level $\sigma_{\mathrm{tgt}}\in(0,1)$:
\begin{equation}
    \bar h
    = \mathcal{H}_{\bar\theta}
      (z_{1:F}^{\sigma_{\mathrm{tgt}}},\sigma_{\mathrm{tgt}};\,z_0,c).
    \label{eq:oracle_input}
\end{equation}
We use the same video noise sample $\epsilon_v$ for both networks.
The partially noised target input retains information about the observed future, giving the online network a training signal for anticipating that future from $z_0$ and $c$.

We apply the alignment loss to the future-token keys and values at a subset $\mathcal{P}$ of the video blocks read by the action branch.
For each $i\in\mathcal{P}$, let $r_i=[K_i^{\mathrm{fut}};V_i^{\mathrm{fut}}]$ denote these features in $h_\theta$, and let $\bar r_i$ denote their counterparts in $\bar h$.
Each selected block has its own two-layer MLP projector $\psi_i$ that predicts $\bar r_i$ from $r_i$.
We minimize the cosine loss over the resulting prediction--target pairs:
\begin{equation}
    \mathcal{L}_{\mathrm{FVA}}
    = \mathbb{E}\!\left[
        1-\cos\!\left(\psi_i(r_i),\operatorname{sg}(\bar r_i)\right)
      \right].
    \label{eq:align}
\end{equation}
The target network and projectors are used only during training, leaving the inference computation in \cref{eq:one_step} unchanged.

\subsection{One-Step Action Distribution Modeling via Drifting}
\label{sec:method_drift}
As outlined in \cref{sec:prelim}, we retain the velocity parameterization used in the action branch of Faster-WAM~\cite{fasterwam}.
Let $u_\phi(a^{\sigma_a},\sigma_a;\,h,c)$ denote the velocity predicted for the noisy action chunk $a^{\sigma_a}$ defined in \cref{eq:interpolation}.
At inference, the action branch evaluates $u_\phi$ exactly once per action chunk, at $\sigma_a=1$.
A single Euler step to $\sigma_a=0$ then yields the entire chunk:
\begin{equation}
    \tilde a = f_\phi(\epsilon_a;\,h,c)
    = \epsilon_a-u_\phi(\epsilon_a,1;\,h,c).
    \label{eq:action_generator}
\end{equation}
During training, we apply the drifting objective in \cref{eq:drift_orig} directly to the one-step action samples $\tilde a$ from \cref{eq:action_generator}.
Specifically, given the same video features $h_\theta$ and context $c$, the action branch maps $G$ independent noise samples $\epsilon_{a,g}\sim\mathcal{N}(0,I)$ to action chunks $\tilde a_g=f_\phi(\epsilon_{a,g};\,h_\theta,c)\sim q_\phi(\cdot | h_\theta,c)$.
If we simply applied the drifting objective to each action chunk as a whole, the kernel would combine deviations across all action components into a single distance. A deviation in one component would then change the attraction and repulsion of all the others, although components such as continuous joint angles and binary gripper commands differ in their statistical properties.
We therefore compute a separate drifting field for the full $H$-step trajectory of each action component, a decomposition similar in spirit to that used in DriftingVLA~\cite{driftingvla2026}. See \cref{tab:drift_geometry} for this drifting field decomposition ablation.
For component $d$, let
\[
    x_{g,d}=(\tilde a_g)_{:,d}\in\mathbb{R}^{H},
    \qquad
    y_d=a_{:,d}\in\mathbb{R}^{H}
\]
denote the sampled and demonstrated trajectories, respectively. Following \citet{deng2026drifting}, we compute the drifting field $\mathbf{V}_{g,d}$ at $x_{g,d}$ by estimating the attraction and repulsion terms in \cref{eq:drift_orig_field} from $y_d$ and $\{x_{j,d}\}_{j\ne g}$, respectively.
We average the fixed-point regression loss in \cref{eq:drift_orig} over all $G$ sampled chunks and $D$ action components to obtain
\begin{equation}
    \mathcal{L}_{\mathrm{drift}}
    = \frac{1}{GD}\sum_{g=1}^{G}\sum_{d=1}^{D}
    \left\|x_{g,d}
    - \operatorname{sg}\!\left(x_{g,d}+\gamma\mathbf{V}_{g,d}\right)
    \right\|_2^2,
    \label{eq:drift_action}
\end{equation}
where $\gamma$ is a fixed drift scale.

The full training objective is
\begin{equation}
    \mathcal{L}
    = \mathcal{L}_{\mathrm{vid}}^{\mathrm{FM}}
    + \lambda_{\mathrm{act}}\mathcal{L}_{\mathrm{act}}^{\mathrm{FM}}
    + \lambda_{\mathrm{FVA}}\mathcal{L}_{\mathrm{FVA}}
    + \mathcal{L}_{\mathrm{drift}}
    .
    \label{eq:total}
\end{equation}
Here, $\mathcal{L}_{\mathrm{vid}}^{\mathrm{FM}}$ is the video flow matching loss, and the auxiliary action flow matching loss $\mathcal{L}_{\mathrm{act}}^{\mathrm{FM}}$ conditions on the features $h_\theta^{\sigma_v}$ from the video flow matching pass.

%% file: sec/4_results.tex
\section{Experiments}
\label{sec:exp}

\input{tables/robotwin}
\input{tables/libero}
\subsection{Experimental Setup}
\label{sec:exp_setup}

\paragraph{Implementation details.}
\ours uses the Faster-WAM~\cite{fasterwam} architecture without modification, with the pretrained Wan2.2-TI2V-5B~\cite{wan2025} DiT~\cite{peebles2023scalable} as the video branch and a separate DiT as the action branch, which attends to video key-value (KV) features every four blocks. We train \ours in a single stage, without embodied pretraining or few-step distillation, following the official training configuration of Faster-WAM~\cite{fasterwam} for each benchmark, on 32 H200 GPUs for RoboTwin 2.0~\cite{chen2025robotwin2} and 8 H200 GPUs for LIBERO~\cite{liu2023libero}.
We apply \fashort to one early, one middle, and one late block, $\mathcal{P}=\{8,20,28\}$, among the 30 video blocks.
We set $\lambda_{\mathrm{FVA}}=\lambda_{\mathrm{act}}=1$ in \cref{eq:total} and use $G=32$ samples per condition, temperatures $\tau\in\{0.02,0.05,0.2\}$ on RoboTwin 2.0~\cite{chen2025robotwin2} and $\tau=0.05$ on LIBERO~\cite{liu2023libero}, and a drift scale $\gamma=2\times10^{-3}$ for the drifting loss.
We measure the latency of all methods in \cref{tab:robotwin} per action chunk on one H100 GPU, including the encoding of the current observation.
For the baselines that we train with consistency distillation~\cite{song2023consistency}, we follow the modality-aware recipe of Flash-WAM~\cite{akbari2026flashwam}.
Refer to \cref{sec:supp_arch,sec:supp_fva,sec:supp_drift,sec:supp_training} for the architecture, \fashort, drifting loss, and training details, and to \cref{sec:supp_eval} for the evaluation protocol and latency measurement.

\paragraph{Benchmarks.}
We train one model per benchmark without mixing training data across benchmarks and evaluate each checkpoint only on the tasks of its benchmark: 50 bimanual tasks of RoboTwin 2.0~\cite{chen2025robotwin2} with 2,500 clean and 25,000 randomized training demonstrations, evaluated over 100 episodes per task in a clean and a randomized setting, and four 10-task suites of LIBERO~\cite{liu2023libero} with 500 demonstrations each.
LIBERO-Plus~\cite{fei2025liberoplus} evaluates the LIBERO~\cite{liu2023libero} model zero-shot on the same tasks under seven perturbation types to test out-of-domain generalization.

\paragraph{Baselines.}
We compare with multi-step WAMs at their default number of sampling steps, namely Motus~\cite{bi2025motus}, LingBot-VA~\cite{li2026lingbotva}, Fast-WAM~\cite{yuan2026fastwam}, its variant Fast-WAM-Joint that generates video and actions jointly, and Faster-WAM~\cite{fasterwam}.
Since \ours shares the architecture of Faster-WAM~\cite{fasterwam}, we reproduce Faster-WAM in our environment with the official training recipe so that the two differ only in their training objectives.
Among distilled one-step WAMs, Flash-WAM~\cite{akbari2026flashwam} applies modality-aware consistency distillation to LingBot-VA~\cite{li2026lingbotva}, and we apply the same recipe to Fast-WAM-Joint~\cite{yuan2026fastwam} and Faster-WAM~\cite{fasterwam}, yielding Fast-WAM-Joint-CD and Faster-WAM-CD.
On RoboTwin 2.0~\cite{chen2025robotwin2}, we also report Light-WAM~\cite{li2026lightwam}, a one-step WAM with a regression decoder trained without distillation.
Since no official checkpoints are available for Fast-WAM-Joint, we use publicly released checkpoints for distillation and report their ten-step success rates; all other results are as reported in prior work~\cite{bi2025motus,li2026lingbotva,yuan2026fastwam,fasterwam,li2026lightwam,akbari2026flashwam}.

\subsection{Main Results}
\label{sec:exp_main}

\paragraph{RoboTwin 2.0.}
We compare \ours with multi-step and one-step WAMs on RoboTwin 2.0~\cite{chen2025robotwin2} in \cref{tab:robotwin}.
With a single forward pass of each branch, \ours achieves an average success rate of $92.6\%$, the highest among single-step models and on par with the $93.1\%$ achieved by 10-step Faster-WAM~\cite{fasterwam}. At a single step, Faster-WAM~\cite{fasterwam} drops to $68.9\%$. Modality-aware consistency distillation~\cite{akbari2026flashwam} recovers most of this drop, bringing Faster-WAM-CD to $90.8\%$.
Even without a pretrained multi-step teacher, \ours outperforms all distilled WAMs in our comparison, with gains of $1.8$\,pp over Faster-WAM-CD and $11.2$\,pp over Flash-WAM~\cite{akbari2026flashwam}.

Faster-WAM-CD shares the architecture of \ours, so the two differ only in training. \ours is trained directly with its two objectives, whereas Faster-WAM-CD distills a multi-step teacher. We examine how the two objectives complement each other in \cref{sec:exp_ablation}.
Furthermore, even without embodied pretraining, \ours outperforms LingBot-VA~\cite{li2026lingbotva} and Motus~\cite{bi2025motus}, which use large-scale embodied pretraining and multi-step sampling.

At 45.5\,ms per action chunk, \ours is on par with $\pi_0$~\cite{black2025pi0} and $\pi_{0.5}$~\cite{black2025pi05} in terms of inference latency.
This corresponds to speedups of $3.9\times$ over 10-step Faster-WAM~\cite{fasterwam} with the same architecture, $89\times$ over LingBot-VA~\cite{li2026lingbotva}, and $31\times$ over Motus~\cite{bi2025motus}.
Together, these results suggest that training both WAM branches directly for one-step control can achieve success rates competitive with multi-step WAMs at substantially lower latency.

\paragraph{LIBERO and LIBERO-Plus.}
We report the results on LIBERO~\cite{liu2023libero} and LIBERO-Plus~\cite{fei2025liberoplus} in \cref{tab:libero,tab:liberoplus}, respectively.
On LIBERO~\cite{liu2023libero}, \ours achieves $98.9\%$ in one step, against $98.4\%$ for the 10-step Faster-WAM~\cite{fasterwam} and $98.7\%$ for the distilled Fast-WAM-Joint-CD and Faster-WAM-CD.
On the out-of-domain LIBERO-Plus~\cite{fei2025liberoplus}, \ours achieves $73.2\%$, outperforming Faster-WAM-CD by $3.0$\,pp.

\subsection{Real-Robot Experiments}
\label{sec:exp_real}

\begin{figure*}[t]
\centering
\includegraphics[width=\textwidth]{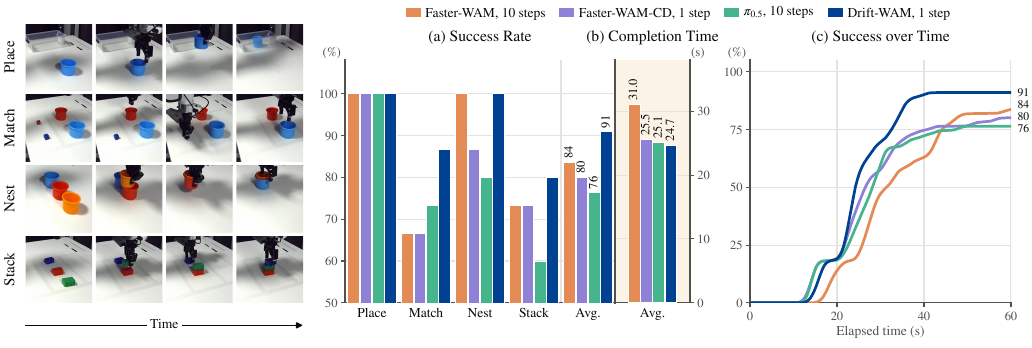}
\caption{\textbf{Real-robot results on a Franka Research 3.} Left: keyframes of successful \ours rollouts on \emph{Place} and \emph{Nest} and of demonstrations on \emph{Match} and \emph{Stack}. (a)~Success rate of fully completed trials, with the axis from 50\%. (b)~Mean completion time of successful trials over the four tasks. (c)~Share of trials completed successfully within a given time, pooled over the four tasks. Each policy runs 10 trials on \emph{Place} and 15 on each other task.}
\label{fig:real_robot}
\end{figure*}
\begin{figure}[t]
\centering
\includegraphics[width=\rolloutfigwidth]{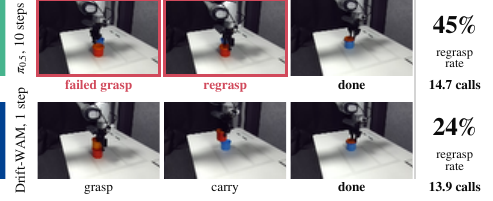}%
\caption{\textbf{Rollouts of $\pi_{0.5}$~\cite{black2025pi05} and \ours on \emph{Nest}.} $\pi_{0.5}$ fails its second grasp and regrasps, whereas \ours completes the task without a regrasp. Right: regrasp rate among successful trials and mean number of policy calls per successful trial, over the four tasks; Faster-WAM~\cite{fasterwam} and Faster-WAM-CD need 14.7 and 14.4 calls.}
\label{fig:rollout}
\end{figure}

\paragraph{Setup.}
We use a Franka Research 3 arm controlled in joint space and collect 50 teleoperated demonstrations for each of the four tasks in \cref{fig:real_robot}:
(i) \emph{Place}: place a cup into a box;
(ii) \emph{Match}: place red and blue cubes into cups of matching colors;
(iii) \emph{Nest}: stack three cups; and
(iv) \emph{Stack}: stack three blocks.
We randomly initialize object positions within a fixed $38\,\mathrm{cm} \times 21\,\mathrm{cm}$ region. We train one multi-task policy per method on all 200 demonstrations. We compare with $\pi_{0.5}$~\cite{black2025pi05}, Faster-WAM~\cite{fasterwam} with 10 action sampling steps, and its one-step distilled variant, Faster-WAM-CD.
We train all models for the same number of iterations and fix the action chunk length at 32, executing the first 24 actions of each chunk before replanning.
All methods use the same fixed set of initial object placements for a fair comparison and a 60\,s time limit per trial.
Additional hardware and training details are provided in \cref{sec:supp_real}.

\paragraph{Results.}
As shown in \cref{fig:real_robot}, \ours achieves the highest average success rate across the four real-robot tasks at $91\%$, compared with $84\%$ for 10-step Faster-WAM~\cite{fasterwam}, $80\%$ for Faster-WAM-CD, and $76\%$ for $\pi_{0.5}$~\cite{black2025pi05}.
Furthermore, \ours completes successful trials in 24.7\,s on average, about $20\%$ less time than the 31.0\,s required by 10-step Faster-WAM~\cite{fasterwam}.
Per task, the gap between $\pi_{0.5}$~\cite{black2025pi05} and \ours is largest on \emph{Nest} and \emph{Stack}, two long-horizon tasks that require precise placement, as in \cref{fig:rollout}. Even in its successful trials, $\pi_{0.5}$~\cite{black2025pi05} retries a failed grasp in $45\%$ of them, compared with $24\%$ for \ours.
\ours also needs the fewest policy calls per successful trial, $13.9$ on average against $14.4$ to $14.7$ for the other models, at a latency per call comparable to that of $\pi_{0.5}$~\cite{black2025pi05} and Faster-WAM-CD. Its one-step actions thus complete a task without additional replanning.

\subsection{Ablation and Analysis}
\label{sec:exp_ablation}

\input{tables/ablation_robotwin}
We summarize the ablations of the video and action objectives in \cref{tab:ablation_robotwin}, of the drifting field in \cref{tab:drift_geometry}, and of the \fashort inputs in \cref{tab:supp_fa_ablation}, and discuss them below.

\paragraph{Video branch.}
With the drifting action branch fixed, we compare video objectives to find what makes the single-pass features useful to the action branch.
\fashort raises success from $89.8\%$ to $92.6\%$ on RoboTwin 2.0~\cite{chen2025robotwin2} and from $71.2\%$ to $73.2\%$ on LIBERO-Plus~\cite{fei2025liberoplus}.
To test whether the target must come from the video branch itself, we align the features with frozen DINOv2~\cite{oquab2024dinov2} features of the ground-truth future, as REPA~\cite{yu2025representation} does, which brings no clear gain across benchmarks.
To test whether a more faithful future helps, we train the video branch to generate the future with the drifting loss, which yields the most faithful future among the four objectives, as shown in \cref{fig:oracle}(b) and \cref{tab:supp_video_quality} of the appendix, yet improves success only modestly.
\Cref{sec:supp_action_error,sec:supp_more_analysis,sec:supp_error_alignment} further analyze the single-pass video features.

\paragraph{Action branch.}
With the video objective of \ours fixed, we test what the one-step action branch needs from its objective.
Flow matching~\cite{lipman2023flow}, which learns a velocity field for multi-step integration, lowers single-step success to $69.7\%$ on RoboTwin 2.0~\cite{chen2025robotwin2} and $72.1\%$ on LIBERO-Plus~\cite{fei2025liberoplus}.
MSE regression directly supervises the one-step action samples, recovering most of the performance lost with one-step flow matching on RoboTwin 2.0~\cite{chen2025robotwin2}.
However, the MSE objective averages over valid action modes.
The drifting loss outperforms MSE by $4.3$\,pp on RoboTwin 2.0~\cite{chen2025robotwin2} and $4.7$\,pp on LIBERO-Plus~\cite{fei2025liberoplus}, suggesting that one-step action generation benefits from explicitly modeling the action distribution.
To test the per-component formulation of \cref{sec:method_drift}, we apply a single drifting field to the whole action chunk, which lowers success on RoboTwin 2.0~\cite{chen2025robotwin2} from $92.6\%$ to $90.8\%$, as shown in \cref{tab:drift_geometry}. A single field measures all action components with one distance, so a deviation in one component changes the attraction and repulsion of the others.
The two objectives are complementary. On RoboTwin 2.0~\cite{chen2025robotwin2}, the drifting loss alone raises success from $68.9\%$ to $89.8\%$ and \fashort alone to $69.7\%$, whereas together they reach $92.6\%$.

\input{tables/fa_inputs}
\paragraph{Inputs of \fashort.}
Finally, we return to the video branch and ask what \fashort itself needs by varying the future inputs of its online and target networks on LIBERO-Plus~\cite{fei2025liberoplus}, as listed in \cref{tab:supp_fa_ablation}.
To test whether the gain comes from the future in the targets or from the alignment itself, we first let the target network also read Gaussian noise, which removes the future from the targets and keeps everything else.
Success then drops to $60.6\%$, below the $71.2\%$ of the model without \fashort.
Second, following recent self-alignment methods for diffusion and flow models~\cite{jiang2026sra,selfflow2026}, we feed the noised future to both networks, at a random noise level for the online network and at a lower one for the target network, which thus sees a cleaner future.
Success is then $69.4\%$, lower than the $73.2\%$ of \fashort, whose only difference is that the online network always reads pure Gaussian noise, exactly as at inference.
Alignment thus helps when its targets carry the ground-truth future and the online network is trained on the input it receives at inference.

%% file: tables/robotwin.tex
\begin{table*}[t]
\centering
\caption{\textbf{Comparison on RoboTwin 2.0~\cite{chen2025robotwin2}.} Success rate (\%) over 50 tasks and latency per action chunk. Steps: forward passes of the video (V) and action (A) branches per chunk. Embodied PT: large-scale embodied pretraining. CD: consistency distillation. Shaded: trained for multi-step inference. \textbf{Bold}/\underline{underline}: best/second-best among models trained for single-step inference.}
\label{tab:robotwin}
\label{tab:latency}%
\footnotesize
\providecommand{\robotwintabsep}{8pt}
\setlength{\tabcolsep}{\robotwintabsep}
\renewcommand{\arraystretch}{1.0}
\newcommand{\gr}[1]{\textcolor{gray}{#1}}
\newcommand{\gain}[1]{\,{\scriptsize\textcolor{ForestGreen}{+#1}}}
\begin{tabular}{lccccccc}
\toprule
\multirow{2}{*}{\textbf{Method}} & \multirow{2}{*}{\textbf{Embodied PT}} & \multicolumn{2}{c}{\textbf{Steps}} & \multirow{2}{*}{\textbf{Clean} $\uparrow$} & \multirow{2}{*}{\textbf{Rand.} $\uparrow$} & \multirow{2}{*}{\textbf{Avg.} $\uparrow$} & \multirow{2}{*}{\textbf{Latency (ms)} $\downarrow$} \\
\cmidrule(lr){3-4}
 & & V & A & & & & \\
\midrule
\multicolumn{8}{l}{\emph{Multi-step inference}} \\
\rowcolor{gray!12} $\pi_0$~\cite{black2025pi0} & \ding{51} & -- & 10 & 65.9 & 58.4 & 62.2 & 40.1 \\
\rowcolor{gray!12} $\pi_{0.5}$~\cite{black2025pi05} & \ding{51} & -- & 10 & 82.7 & 76.8 & 79.8 & 44.5 \\
\rowcolor{gray!12} Motus~\cite{bi2025motus} & \ding{51} & 10 & 10 & 88.7 & 87.0 & 87.8 & 1403 \\
\rowcolor{gray!12} LingBot-VA~\cite{li2026lingbotva} & \ding{51} & 25 & 50 & 92.9 & 91.6 & 92.2 & 4049 \\
\rowcolor{gray!12} Fast-WAM~\cite{yuan2026fastwam} & \ding{55} & 1 & 10 & 91.9 & 91.8 & 91.8 & 239.9 \\
\rowcolor{gray!12} Fast-WAM-Joint~\cite{yuan2026fastwam} & \ding{55} & 10 & 10 & 88.7 & 88.1 & 88.4 & 421.8 \\
\rowcolor{gray!12} Faster-WAM~\cite{fasterwam} & \ding{55} & 1 & 10 & 93.2 & 93.0 & 93.1 & 175.9 \\
\midrule
\multicolumn{8}{l}{\emph{Single-step inference}} \\
\rowcolor{gray!12} Faster-WAM~\cite{fasterwam} & \ding{55} & 1 & 1 & 69.1 & 68.8 & 68.9 & 45.5 \\
Light-WAM~\cite{li2026lightwam} & \ding{55} & 1 & 1 & 76.4 & 76.3 & 76.4 & \underline{47.5} \\
Flash-WAM~\cite{akbari2026flashwam} (LingBot-VA-CD) & \ding{51} & 1 & 1 & 82.6 & 80.3 & 81.4 & 157.4 \\
Fast-WAM-Joint-CD & \ding{55} & 1 & 1 & 87.1 & 88.0 & 87.6 & 47.9 \\
Faster-WAM-CD & \ding{55} & 1 & 1 & \underline{91.0} & \underline{90.6} & \underline{90.8} & \textbf{45.5} \\
\midrule
\rowcolor{our_color!10} \textcolor{our_color}{\textbf{\ours (Ours)}} & \OC{\ding{55}} & \OC{1} & \OC{1} & \OC{\textbf{93.5}} & \OC{\textbf{91.8}} & \OC{\textbf{92.6}} & \OC{\textbf{45.5}} \\
\bottomrule
\end{tabular}
\end{table*}

%% file: tables/libero.tex
\providecommand{\liberowidthA}{211pt}
\providecommand{\liberowidthB}{261pt}
\providecommand{\liberosep}{\hfill}
\begin{table*}[t]
\centering
\begin{minipage}[t]{\liberowidthA}
\centering
\caption{\textbf{Comparison on LIBERO~\cite{liu2023libero}.} Success rate (\%) on the four suites. Steps as in \protect\cref{tab:robotwin}. \textbf{Bold}/\underline{underline}: best/second-best among one-step WAMs.}
\label{tab:libero}
\providecommand{\libfont}{\footnotesize}\providecommand{\libtabsepA}{2.45pt}\providecommand{\libtabsepB}{2.05pt}
\libfont
\setlength{\tabcolsep}{\libtabsepA}
\renewcommand{\arraystretch}{1.05}
\begin{tabular}{@{}lccccccc@{}}
\toprule
\multirow{2}{*}{\textbf{Method}} & \multicolumn{2}{c}{\textbf{Steps}} & \multicolumn{5}{c}{\textbf{LIBERO}} \\
\cmidrule(lr){2-3}\cmidrule(lr){4-8}
& V & A & Spatial & Object & Goal & Long & \textbf{Avg.} \\
\midrule
\rowcolor{gray!12} \emph{VLAs} & & & & & & & \\
\rowcolor{gray!12} $\pi_0$~\cite{black2025pi0} & -- & 10 & 96.8 & 98.8 & 95.8 & 85.2 & 94.1 \\
\rowcolor{gray!12} $\pi_{0.5}$~\cite{black2025pi05} & -- & 10 & 98.8 & 98.2 & 98.0 & 92.4 & 96.9 \\
\midrule
\rowcolor{gray!12} \emph{Multi-step WAMs} & & & & & & & \\
\rowcolor{gray!12} LingBot-VA~\cite{li2026lingbotva} & 20 & 50 & 98.5 & 99.6 & 97.2 & 98.5 & 98.5 \\
\rowcolor{gray!12} Fast-WAM~\cite{yuan2026fastwam} & 1 & 10 & 98.2 & 100 & 97.0 & 95.2 & 97.6 \\
\rowcolor{gray!12} Fast-WAM-Joint~\cite{yuan2026fastwam} & 10 & 10 & 98.6 & 99.2 & 98.4 & 96.8 & 98.3 \\
\rowcolor{gray!12} Faster-WAM~\cite{fasterwam} & 1 & 10 & 98.6 & 99.8 & 98.0 & 97.2 & 98.4 \\
\midrule
\emph{One-step WAMs} & & & & & & & \\
Flash-WAM~\cite{akbari2026flashwam} & 1 & 1 & 96.0 & 92.6 & 96.0 & 95.8 & 95.1 \\
Fast-WAM-Joint-CD & 1 & 1 & \textbf{99.2} & \textbf{100} & \textbf{98.6} & 97.0 & \underline{98.7} \\
Faster-WAM-CD & 1 & 1 & 98.8 & \underline{99.8} & \underline{97.6} & \textbf{98.6} & \underline{98.7} \\
\midrule
\rowcolor{our_color!10} \textcolor{our_color}{\textbf{\ours (Ours)}} & \OC{1} & \OC{1} & \OC{\underline{99.0}} & \OC{99.4} & \OC{\textbf{98.6}} & \OC{\underline{98.4}} & \OC{\textbf{98.9}} \\
\bottomrule
\end{tabular}
\end{minipage}\liberosep
\begin{minipage}[t]{\liberowidthB}
\input{tables/liberoplus}
\end{minipage}
\end{table*}

%% file: tables/liberoplus.tex
\centering
\caption{\textbf{Comparison on LIBERO-Plus~\cite{fei2025liberoplus}.} Zero-shot success rate (\%) of the LIBERO~\cite{liu2023libero} policies under seven perturbation types.
Steps as in \protect\cref{tab:robotwin}. AR: autoregressive decoding. \textbf{Bold}/\underline{underline}: best/second-best among one-step WAMs.}
\label{tab:liberoplus}
\providecommand{\libfont}{\footnotesize}\providecommand{\libtabsepB}{2.05pt}
\libfont
\setlength{\tabcolsep}{\libtabsepB}
\renewcommand{\arraystretch}{1.05}
\begin{tabular}{@{}lcccccccccc@{}}
\toprule
\multirow{2}{*}{\textbf{Method}} & \multicolumn{2}{c}{\textbf{Steps}} & \multicolumn{7}{c}{\textbf{Perturbation}} & \multirow{2}{*}{\textbf{Avg.}} \\
\cmidrule(lr){2-3}\cmidrule(lr){4-10}
& V & A & Cam. & Rob. & Lang. & Light & Bkg. & Noise & Lay. & \\
\midrule
\rowcolor{gray!12} \emph{VLAs} & & & & & & & & & & \\
\rowcolor{gray!12} OpenVLA-OFT~\cite{kim2025oft} & -- & 1 & 56.4 & 31.9 & 79.5 & 88.7 & 93.3 & 75.8 & 74.2 & 69.6 \\
\rowcolor{gray!12} $\pi_0$~\cite{black2025pi0} & -- & 10 & 13.8 & 6.0 & 58.8 & 85.0 & 81.4 & 79.0 & 68.9 & 53.6 \\
\rowcolor{gray!12} $\pi_0$-FAST~\cite{pertsch2025fast} & -- & AR & 65.1 & 21.6 & 61.0 & 73.2 & 73.2 & 74.4 & 68.8 & 61.6 \\
\midrule
\rowcolor{gray!12} \emph{Multi-step WAMs} & & & & & & & & & & \\
\rowcolor{gray!12} Fast-WAM~\cite{yuan2026fastwam} & 1 & 10 & 18.8 & 45.7 & 70.1 & 83.2 & 45.7 & 29.8 & 62.7 & 49.1 \\
\rowcolor{gray!12} Fast-WAM-Joint~\cite{yuan2026fastwam} & 10 & 10 & 36.5 & 64.5 & 91.3 & 89.7 & 54.1 & 54.9 & 78.8 & 66.5 \\
\rowcolor{gray!12} Faster-WAM~\cite{fasterwam} & 1 & 10 & 40.0 & 70.2 & 93.8 & 95.3 & 58.3 & 63.8 & 80.9 & 71.2 \\
\midrule
\emph{One-step WAMs} & & & & & & & & & & \\
Fast-WAM-Joint-CD & 1 & 1 & \underline{39.6} & 66.0 & 89.1 & 92.2 & 58.9 & 57.6 & 78.3 & 68.1 \\
Faster-WAM-CD & 1 & 1 & 37.2 & \underline{69.5} & \underline{93.0} & \underline{93.4} & \underline{59.4} & \textbf{63.4} & \underline{80.1} & \underline{70.2} \\
\midrule
\rowcolor{our_color!10} \textcolor{our_color}{\textbf{\ours (Ours)}} & \OC{1} & \OC{1} & \OC{\textbf{53.1}} & \OC{\textbf{69.8}} & \OC{\textbf{93.3}} & \OC{\textbf{95.2}} & \OC{\textbf{61.0}} & \OC{\underline{60.9}} & \OC{\textbf{82.6}} & \OC{\textbf{73.2}} \\
\bottomrule
\end{tabular}

%% file: tables/ablation_robotwin.tex
\providecommand{\ablopen}{}\providecommand{\ablmid}{}\providecommand{\ablclose}{}
\begin{table}[t]
\centering
\ablopen
\caption{\textbf{Ablation of the branch objectives.} Single-step success rate (\%).
 \textbf{Bold}/\underline{underline}: best/second-best.}
\label{tab:ablation_robotwin}
\footnotesize
\setlength{\tabcolsep}{4.58pt}
\renewcommand{\arraystretch}{1.05}
\newsavebox{\abltabbox}
\sbox{\abltabbox}{\begin{tabular}{llccccc}
\toprule
\multicolumn{2}{c}{\textbf{Objective}} & \multicolumn{3}{c}{\textbf{RoboTwin 2.0}} & \multirow{2}{*}{\textbf{LIBERO}} & \multirow{2}{*}{\textbf{LIBERO-Plus}} \\
\cmidrule(lr){1-2}\cmidrule(lr){3-5}
Video & Action & Clean & Rand. & \textbf{Avg.} & & \\
\midrule
FM & FM & 69.1 & 68.8 & 68.9 & \underline{98.7} & 70.4 \\
\midrule
FM & Drift & 90.4 & 89.2 & 89.8 & 98.4 & 71.2 \\
Drift & Drift & \underline{90.5} & \underline{90.5} & \underline{90.5} & 98.6 & 71.7 \\
REPA & Drift & 89.5 & 89.6 & 89.5 & 98.2 & 70.7 \\
\midrule
FVA & FM & 70.3 & 69.0 & 69.7 & 98.3 & \underline{72.1} \\
FVA & MSE & 88.9 & 87.7 & 88.3 & 98.6 & 68.5 \\
\midrule
\rowcolor{our_color!10} \OC{\textbf{FVA}} & \OC{\textbf{Drift}} & \OC{\textbf{93.5}} & \OC{\textbf{91.8}} & \OC{\textbf{92.6}} & \OC{\textbf{98.9}} & \OC{\textbf{73.2}} \\
\bottomrule
\end{tabular}}
\usebox{\abltabbox}
\ablmid
\input{tables/drift_geometry}
\ablclose
\end{table}

%% file: tables/drift_geometry.tex
\providecommand{\geomvspace}{\vspace{0.7em}}\providecommand{\geomtabwidth}{\wd\abltabbox}
\geomvspace
\caption{\textbf{Geometry of the drifting field.} Success rate (\%) on RoboTwin 2.0~\cite{chen2025robotwin2}.}
\label{tab:drift_geometry}
\begin{tabularx}{\geomtabwidth}{l*{3}{>{\centering\arraybackslash}X}}
\toprule
\textbf{Drifting field} & Clean & Rand. & \textbf{Avg.} \\
\midrule
Whole chunk & 91.4 & 90.2 & 90.8 \\
\rowcolor{our_color!10} \textcolor{our_color}{\textbf{Per component (Ours)}} & \OC{\textbf{93.5}} & \OC{\textbf{91.8}} & \OC{\textbf{92.6}} \\
\bottomrule
\end{tabularx}

%% file: tables/fa_inputs.tex
\begin{table*}[t]
\centering
\caption{\textbf{Ablation of the \fashort inputs.} Zero-shot success rate (\%) on LIBERO-Plus~\cite{fei2025liberoplus} under the seven perturbation types of \protect\cref{tab:liberoplus}. Online and target input: future input of the online and target networks, where $\delta\sim\mathcal{U}[0.25,0.5]$. Each row is a single training run. \textbf{Bold}: best.}
\label{tab:supp_fa_ablation}
\footnotesize
\setlength{\tabcolsep}{4pt}
\begin{tabular}{@{}llcccccccc@{}}
\toprule
\textbf{Online input} & \textbf{Target input} & \textbf{Cam.} & \textbf{Rob.} & \textbf{Lang.} & \textbf{Light} & \textbf{Bkg.} & \textbf{Noise} & \textbf{Lay.} & \textbf{Avg.} \\
\midrule
\multicolumn{2}{@{}l}{Without \fashort} & 46.8 & 68.8 & \textbf{94.7} & 93.8 & 60.1 & 59.5 & 78.8 & 71.2 \\
\midrule
Gaussian noise & Gaussian noise & 27.1 & 61.0 & 84.0 & 88.0 & 52.9 & 44.0 & 74.4 & 60.6 \\
Future, $\sigma_v\sim\mathcal{U}[0,1]$ & Future, $\max(\sigma_v-\delta,0)$ & 43.7 & 61.6 & 92.4 & \textbf{95.3} & 60.2 & 57.6 & 80.8 & 69.4 \\
\midrule
\rowcolor{our_color!10} \OC{Gaussian noise} & \OC{Future, $\sigma_{\mathrm{tgt}}\sim\mathcal{U}[0.5,0.75]$} & \OC{\textbf{53.1}} & \OC{\textbf{69.8}} & \OC{93.3} & \OC{95.2} & \OC{\textbf{61.0}} & \OC{\textbf{60.9}} & \OC{\textbf{82.6}} & \OC{\textbf{73.2}} \\
\bottomrule
\end{tabular}
\end{table*}

%% file: sec/5_conclusion.tex
\section{Conclusion}
\label{sec:conclusion}
We present \ours, a one-step WAM trained directly without a pretrained multi-step teacher.
Our analysis of what each branch needs for one-step control motivates \fashort for learning future-aligned video features and a drifting loss for one-step action generation. \ours achieves the highest success rates among the evaluated one-step WAMs across simulation benchmarks and real-robot tasks.

\paragraph{Limitations and future work.}
Running the target network and sampling multiple actions for the drifting loss add computational cost at training time.
Future work could exploit one-step inference to reduce the cost of fine-tuning WAMs with reinforcement learning over long-horizon rollouts. As a reactive policy, \ours also lacks the high-level reasoning needed to plan multi-stage tasks, resolve ambiguous instructions, or recover from failures, which a high-level planner could complement.

%% file: sec/X_suppl.tex
\suppfrontmatter
\appendix

\suppintroend

\section{Implementation Details}
\label{sec:supp_impl}

Unless stated otherwise, the models for RoboTwin 2.0~\cite{chen2025robotwin2} and LIBERO~\cite{liu2023libero} share all settings.

\subsection{Architecture and Initialization}
\label{sec:supp_arch}
\ours uses the Faster-WAM~\cite{fasterwam} architecture and initialization.
The video branch is the 30-block Wan2.2-TI2V-5B~\cite{wan2025} DiT~\cite{peebles2023scalable} of width 3072, initialized from its pretrained weights.
The action branch is a 30-block DiT~\cite{peebles2023scalable} of width 1024, initialized from Wan2.2~\cite{wan2025} weights interpolated to its width except for its action encoder and output head, which are randomly initialized.
The VAE and the T5 text encoder are frozen, and the remaining modules are trained.
With $4\times$ temporal compression after the first frame, the VAE encodes 9 frames into the current latent frame $z_0$ and $F=2$ future latent frames, and the action chunk has $H=32$ steps.
On RoboTwin 2.0~\cite{chen2025robotwin2} and LIBERO~\cite{liu2023libero}, the action dimension is $D=14$ and $D=7$, and the proprioceptive state $s$ has 14 and 8 dimensions, respectively.
Both branches cross-attend to the T5 embeddings of the instruction $\ell$ and one token that a proprioception encoder computes from $s$.
The two branches are coupled by the SparseMoT of Faster-WAM~\cite{fasterwam}, which pairs the $i$-th action block with the $i$-th video block and lets them interact only at the eight condition layers $\mathcal{C}=\{0,4,\dots,28\}$.
At $j\in\mathcal{C}$, the action queries attend to $[K'_j;K_A]$ and $[V'_j;V_A]$, the fused video keys and values concatenated with those of the action tokens.
In the other 22 action blocks, self-attention covers only the action tokens and carries the injected future information forward, and video queries always attend only to video tokens.
The fused keys and values follow the Interval KV-Fusion of Faster-WAM~\cite{fasterwam}, a learned convex combination over the video blocks since the previous condition layer $j^-$:
\begin{equation}
  (K'_j, V'_j) = \sum_{i\in\mathcal{I}_j} \operatorname{softmax}(\beta_j)_i\,(K_i, V_i),
  \label{eq:kv_fusion}
\end{equation}
where $\mathcal{I}_j=(j^-, j]$, $\mathcal{I}_0=\{0\}$, and the keys $K_i$ are taken after RMSNorm and RoPE~\cite{su2024roformer}.
The fusion logits $\beta_j$ are initialized to put 99.3\% of the weight on block $j$.

\subsection{Future Video Alignment}
\label{sec:supp_fva}
We align the per-block keys and values $(K_i,V_i)$ before the fusion of \cref{eq:kv_fusion} at one early, one middle, and one late block, $\mathcal{P}=\{8,20,28\}\subset\mathcal{C}$, with $\lambda_{\mathrm{FVA}}=1$, and the action branch reads them through the fused $(K'_i,V'_i)$ at these condition layers.
Each projector $\psi_i$ applies LayerNorm~\cite{ba2016layer}, a linear layer from 6144 to 12288 channels, GELU, and a linear layer back to 6144 channels to each future token of $r_i$.
We align only the future tokens, since the features of the current observation tokens do not depend on the future input under the attention mask.
The cosine in \cref{eq:align} is computed per future token and attention head after centering the predictions and targets over the future tokens of each sample, and is averaged over tokens, heads, keys and values, and the blocks in $\mathcal{P}$.
We draw $\sigma_{\mathrm{tgt}}\sim\mathcal{U}[0.5,0.75]$ once per sample.
The target network is an EMA of the video branch, updated after every optimizer step as $\bar\theta\leftarrow\mu_t\bar\theta+(1-\mu_t)\theta$ with $\mu_t=\min(0.9999,\,1-t^{-0.75})$ after $t$ updates.

\subsection{Drifting Loss}
\label{sec:supp_drift}
We compute the drifting field $\mathbf{V}_{g,d}$ of \cref{eq:drift_action} without gradient, separately for each training condition and each action component $d$ over its valid horizon $L\le H$.
We omit $d$ below and write $x_g,y\in\mathbb{R}^{L}$ for the $g$-th sample and the demonstrated trajectory.

\paragraph{Field.}
Substituting the attraction and repulsion terms of \cref{eq:drift_orig_field} into $\mathbf{V}_{p,q}=\mathbf{V}^{+}_{p}-\mathbf{V}^{-}_{q}$ gives, as in \citet{deng2026drifting},
\begin{equation}
  \mathbf{V}_{p,q}(x)=\frac{1}{Z_pZ_q}\,\mathbb{E}_{y^{+}\sim p,\,y^{-}\sim q}\bigl[k(x,y^{+})\,k(x,y^{-})\,(y^{+}-y^{-})\bigr].
  \label{eq:supp_field}
\end{equation}
We estimate the expectations over $p$ and $q$ from $y$ and the other samples $\{x_j\}_{j\ne g}$, respectively, with a normalized kernel that absorbs $1/(Z_pZ_q)$.

\paragraph{Normalized kernel.}
As in \citet{deng2026drifting}, we use the normalized coordinates $\tilde x=x/S$ with $S=\rho/\sqrt{L}$, where $\rho$ is the mean distance between the samples and the references $x'$, \ie, the samples and $y$.
The normalized kernel at temperature $\tau$ is the geometric mean of a softmax over the references and a softmax over the samples,
\begin{equation}
  \tilde k(x_g,x')=\bigl[\operatorname{softmax}_{x'}(-\eta_{g,x'})\,\operatorname{softmax}_{g}(-\eta_{g,x'})\bigr]^{1/2},
  \label{eq:kernel}
\end{equation}
where $\eta_{g,x'}=\|x_g-x'\|/(\rho\tau)$ and self-pairs are masked.
The field on sample $g$ is then the empirical counterpart of \cref{eq:supp_field},
\begin{equation}
  \mathbf{V}^{\tau}_g=\sum_{y^{+}}\sum_{y^{-}}\tilde k(x_g,y^{+})\,\tilde k(x_g,y^{-})\,(\tilde y^{+}-\tilde y^{-}),
  \label{eq:force}
\end{equation}
where $y^{+}$ and $y^{-}$ run over the references that estimate $p$ and $q$, respectively.

\paragraph{Drift normalization and loss.}
We normalize the field of each temperature by $\lambda_\tau=\bigl(\mathbb{E}\bigl[\tfrac{1}{L}\|\mathbf{V}^{\tau}_g\|^2\bigr]\bigr)^{1/2}$ and sum over the temperatures $\tau\in\mathcal{T}$:
\begin{equation}
  \tilde{\mathbf{V}}_g=\sum_{\tau\in\mathcal{T}}\mathbf{V}^{\tau}_g/\lambda_\tau,
  \label{eq:field_norm}
\end{equation}
with $\mathcal{T}=\{0.02,0.05,0.2\}$ on RoboTwin 2.0~\cite{chen2025robotwin2} and $\mathcal{T}=\{0.05\}$ on LIBERO~\cite{liu2023libero}.
We then implement \cref{eq:drift_action} in the normalized coordinates as
\begin{equation}
  \mathcal{L}_{\mathrm{drift}}=\mathbb{E}\Bigl[\tfrac{1}{L}\bigl\|\tilde x_g-\operatorname{sg}\bigl(\tilde x_g+\gamma\tilde{\mathbf{V}}_g\bigr)\bigr\|^2\Bigr],
  \label{eq:supp_drift_action}
\end{equation}
averaged over the samples, the action components, and the batch.
The drift scale $\gamma=2\times10^{-3}$ is set to bring the gradient of $\mathcal{L}_{\mathrm{drift}}$ on the action branch to the order of that of $\mathcal{L}^{\mathrm{FM}}_{\mathrm{act}}$; at $\gamma=1$, the drift gradient is about $10^{3}$ times larger.

\paragraph{Flow matching anchor.}
\begin{figure}[t]
\centering
\includegraphics[width=\suppanchorwidth]{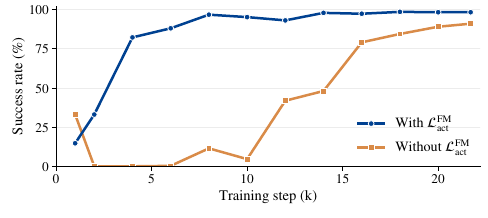}%
\caption{\textbf{Effect of the flow matching anchor.} LIBERO~\cite{liu2023libero} success rate (\%) over training of the drifting action branch with and without $\mathcal{L}^{\mathrm{FM}}_{\mathrm{act}}$, both with a flow matching video branch.}
\label{fig:supp_anchor}
\end{figure}
We keep the auxiliary action flow matching loss $\mathcal{L}^{\mathrm{FM}}_{\mathrm{act}}$ of \cref{eq:total} as an anchor, since we found that the drifting loss alone converges slowly early in training, as shown in \cref{fig:supp_anchor}.

\subsection{Training}
\label{sec:supp_training}

\paragraph{Flow matching.}
As in Faster-WAM~\cite{fasterwam}, the noise levels $\sigma_v$ and $\sigma_a$ of $\mathcal{L}^{\mathrm{FM}}_{\mathrm{vid}}$ and $\mathcal{L}^{\mathrm{FM}}_{\mathrm{act}}$ are sampled with a shift of 5, and the losses are weighted as in Wan2.2~\cite{wan2025}.

\paragraph{Optimization.}
We use AdamW~\cite{loshchilov2019decoupled} with $\beta=(0.9,0.95)$, weight decay $0.01$, gradient clipping at norm $1.0$, and BF16 mixed precision.
The learning rate of $10^{-4}$ is warmed up linearly over the first 5\% of training and then decays with a cosine schedule.
On LIBERO~\cite{liu2023libero}, we train for 21,700 steps, or 10 epochs, at global batch 128 on 8 H200 GPUs.
On RoboTwin 2.0~\cite{chen2025robotwin2}, we follow the official budget of Faster-WAM~\cite{fasterwam}: 29,355 steps at global batch 1024 on 32 H200 GPUs.

\paragraph{Schedule.}
At training step $t$, \fashort and the drifting loss are weighted by
\begin{equation}
  \alpha_t=\min\bigl(t/T_{\mathrm{w}},1\bigr),
  \label{eq:supp_schedule}
\end{equation}
where $T_{\mathrm{w}}$ is the number of learning-rate warm-up steps, 1,468 on RoboTwin 2.0~\cite{chen2025robotwin2} and 1,085 on LIBERO~\cite{liu2023libero}.

\paragraph{Training cost.}
On one node of 8 H200 GPUs with our RoboTwin 2.0~\cite{chen2025robotwin2} recipe, \ours trains at 9.3 samples per second, against 9.6 for Faster-WAM~\cite{fasterwam}, so \fashort and the drifting loss together add less than 4\% to the time of a training step.
\ours trains for the same number of steps as Faster-WAM~\cite{fasterwam}, whereas the CD baselines start from a trained multi-step model and add a distillation stage.

\section{Evaluation Details}
\label{sec:supp_eval}

\paragraph{Simulation benchmarks.}
We follow the evaluation protocol of Faster-WAM~\cite{fasterwam}.
In our harness, each policy executes the first 28 actions of each 32-action chunk on RoboTwin 2.0~\cite{chen2025robotwin2} and the first 10 on LIBERO~\cite{liu2023libero} before replanning.

\paragraph{Latency.}
We measure the latency per 32-action chunk at batch size 1 in BF16 on one H100 NVL GPU.
For \ours and the Faster-WAM~\cite{fasterwam} and Fast-WAM~\cite{yuan2026fastwam} models, we average 50 calls after 30 warm-up calls; each call includes the VAE encoding of the current frame but not text encoding, which runs once per episode.
We measure $\pi_0$~\cite{black2025pi0} and $\pi_{0.5}$~\cite{black2025pi05} with ten flow steps in their JAX implementations, including their image encoders.
We measure Flash-WAM~\cite{akbari2026flashwam} and LingBot-VA~\cite{li2026lingbotva} at their deployed RoboTwin~\cite{chen2025robotwin2} input of $256\times320$ pixels, including the VAE encoding of the frames observed during the previous chunk but not their key-value caching.
LingBot-VA~\cite{li2026lingbotva} uses its default video guidance of 5, so each forward pass has batch size 2, and a chunk takes 25 video passes, 50 action passes, and one pass that caches the generated video; Flash-WAM~\cite{akbari2026flashwam} takes one pass of each.
We run Motus~\cite{bi2025motus} with its released RoboTwin~\cite{chen2025robotwin2} policy as two calls of 16 actions without decoding the predicted frames, and Light-WAM~\cite{li2026lightwam} with its released RoboTwin~\cite{chen2025robotwin2} configuration in the same scope as \ours.

\section{Real-Robot Details}
\label{sec:supp_real}

\paragraph{Hardware.}
A Franka Research 3 arm with a Robotiq 2F-85 gripper is observed by two exterior ZED 2i cameras and a wrist-mounted ZED Mini, recorded at $180\times320$ pixels and 15\,Hz.

\paragraph{Tasks and demonstrations.}
We collect 50 demonstrations per task by teleoperation with a VR controller, each lasting 11 to 44\,s.
The instructions of the four tasks are as follows:
\begin{itemize}
    \item \emph{Place}: ``put the blue cup in the box''
    \item \emph{Match}: ``put the red cube in the red cup and the blue cube in the blue cup''
    \item \emph{Nest}: ``stack the orange cup in the red cup, then in the blue cup''
    \item \emph{Stack}: ``stack the green block on the red block, then the blue block on top''
\end{itemize}

\paragraph{Training.}
Every policy is trained for 10,020 steps at batch size 128.

\paragraph{Inputs and outputs.}
Each policy reads the three views and the joint and gripper state; the WAMs tile the views into one $288\times320$ frame, and $\pi_{0.5}$~\cite{black2025pi05} reads them at $224\times224$.
Each chunk has 32 steps of seven joint positions relative to the current joints and an absolute gripper command, and the robot executes the first 24 steps before the next query.

\paragraph{Regrasps.}
We count a grasp at each closing of the gripper command and call a successful trial a regrasp when it has more grasps than the task requires, one on \emph{Place} and two on the other tasks.

\section{Analyses of Future Video Alignment}
\label{sec:supp_fa_ablation}

\subsection{Analysis of Video Training Objectives}
\label{sec:supp_action_error}\label{sec:supp_recon}
Following the oracle study of mimic-video~\cite{pai2025mimicvideo}, we detail the analysis of \cref{fig:oracle}(a).
We use the final RoboTwin 2.0~\cite{chen2025robotwin2} models of \cref{tab:ablation_robotwin} whose video branch is trained with flow matching, REPA~\cite{yu2025representation}, the drifting loss, or \fashort, all with the drifting action branch.
For eight held-out anchors per task, 400 in total, the video branch reads either Gaussian noise, as at inference, or the true future latents noised to level $\sigma$ with the same noise, and the action branch generates eight one-step chunks from the resulting keys and values.
The error of an anchor is the squared error between these chunks and the demonstration, averaged over the chunks, the valid steps, and the arm joints, and we compare models by the geometric mean of the per-anchor error ratio, since the errors are heavy-tailed.
For all four objectives, the true future at $\sigma=0.5$ lowers the error by $2.6\times$ to $2.9\times$.
With Gaussian noise, the error relative to FM is $1.14$ for REPA~\cite{yu2025representation}, $0.96$ for the drifting video branch, and $0.90$ for \fashort, which lowers the error on 36 of the 50 tasks with a sign-test $p$-value of $0.003$.
With the true future, \fashort lowers the error relative to FM by only $3\%$, which suggests that most of its gain comes from a smaller gap between the single-pass and true-future inputs rather than from a uniformly better action branch.

For the feature alignment, we average the future-token keys and values of each block into one feature per anchor, compute CKNNA~\cite{huh2024platonic} with $k=10$ between the L2-normalized single-pass and true-future features following REPA~\cite{yu2025representation}, and average it over the fused keys and values read by the action branch.
CKNNA~\cite{huh2024platonic} is $0.57$, $0.52$, $0.65$, and $0.74$ for FM, REPA~\cite{yu2025representation}, the drifting video branch, and \fashort, and linear CKA~\cite{kornblith2019similarity} gives the same order.
\fashort raises CKNNA~\cite{huh2024platonic} over FM on both the aligned blocks, from $0.63$ to $0.85$, and the other blocks, from $0.61$ to $0.79$, and with the lowest true-future error of the four objectives, it does not degrade the true-future reference features.
For \cref{fig:oracle}(d), we compute the same CKNNA~\cite{huh2024platonic} at 2k, 5k, 10k, and 20k steps and at the end of training.

\paragraph{One-step video quality.}
\begin{table}[t]
\centering
\caption{\textbf{One-step video quality and feature alignment.} Video objectives of \protect\cref{tab:ablation_robotwin}, with the success rates of that table and the other metrics on 400 held-out RoboTwin 2.0~\cite{chen2025robotwin2} anchors. FVD~\cite{unterthiner2018fvd} and PSNR compare the decoded one-step and true futures. \textbf{Bold}: best.}
\label{tab:supp_video_quality}
\footnotesize
\setlength{\tabcolsep}{4pt}
\begin{tabular}{@{}lcccc@{}}
\toprule
\textbf{Video objective} & \textbf{Success (\%)} & \textbf{CKNNA}\,$\uparrow$ & \textbf{FVD}\,$\downarrow$ & \textbf{PSNR}\,$\uparrow$ \\
\midrule
FM & 89.8 & 0.57 & 48.2 & \textbf{30.5} \\
REPA & 89.5 & 0.52 & 229.4 & 25.6 \\
Drift & 90.5 & 0.65 & \textbf{39.5} & 30.4 \\
\rowcolor{our_color!10} \OC{\textbf{FVA}} & \OC{\textbf{92.6}} & \OC{\textbf{0.74}} & \OC{300.0} & \OC{24.9} \\
\bottomrule
\end{tabular}
\end{table}
For \cref{fig:oracle}(b), the video branch generates the future from the same Gaussian noise with the single Euler step of \cref{eq:action_generator}, and we compute FVD~\cite{unterthiner2018fvd} between the decoded generated and true futures of the 400 anchors from the I3D logits of the eight future frames, as listed in \cref{tab:supp_video_quality}.
Across the four objectives, success correlates with CKNNA~\cite{huh2024platonic} at $0.97$ and with video quality, the negated FVD~\cite{unterthiner2018fvd}, at $-0.56$; this negative correlation is driven mainly by \fashort, which generates the least faithful future.

\subsection{Visualization of Per-Token Feature Gaps }
\label{sec:supp_more_analysis}
\begin{figure*}[t]
\centering
\includegraphics[width=\linewidth]{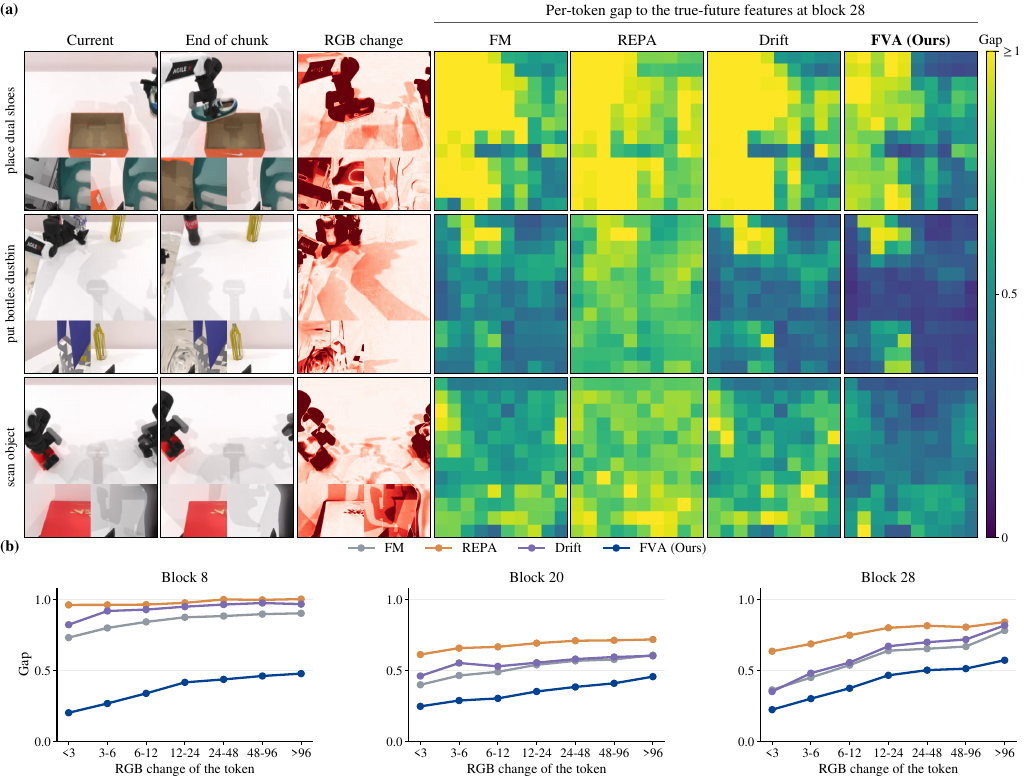}
\caption{{} \textbf{Gap between the single-pass and true-future features on RoboTwin 2.0~\cite{chen2025robotwin2}.} (a)~Per-token gap maps at block 28, aligned with the frames on the left, for three held-out anchors of the clean setting. (b)~Mean gap over 67 held-out anchors versus the RGB change of the token. Video objectives as in \protect\cref{tab:supp_video_quality}.}
\label{fig:supp_kv_spatial}
\end{figure*}
\begin{figure*}[t]
\centering
\includegraphics[width=0.8\linewidth]{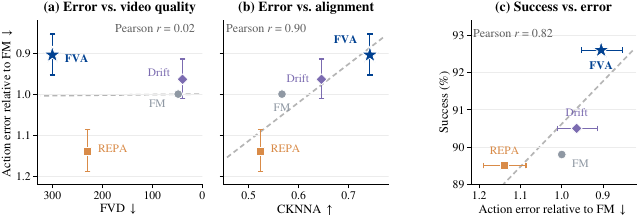}%
\caption{{} \textbf{Action error versus video quality, alignment, and success on RoboTwin 2.0~\cite{chen2025robotwin2}.} (a, b)~One-step action error relative to FM versus FVD~\cite{unterthiner2018fvd} and CKNNA~\cite{huh2024platonic}. (c)~Task success versus this error. As in \protect\cref{fig:oracle}, better values lie up or to the right, and Pearson $r$ uses the negated error. Bars: 90\% confidence intervals.}
\label{fig:supp_error_metrics}
\end{figure*}
To locate where in the image the single-pass features lack future information, we compare them with the true-future features token by token for the four video objectives on every sixth of the 400 anchors of \cref{sec:supp_action_error}, 67 in total.
For the fused values $V'_j$ at blocks $j=8$, 20, and 28, we center both values at each token position by their means over the anchors and define the gap of a token as the Euclidean distance between the centered values divided by the norm of the centered true-future value.
We relate the gap in the last future latent frame to the RGB change of the token, the mean absolute change of its $32\times32$ pixels between the current frame and the end of the action chunk on a 0--255 scale.
For all objectives and blocks, the gap grows with the RGB change, as shown in \cref{fig:supp_kv_spatial}(b); at block 28, the gap of FM is $0.36$ on tokens with an RGB change below 3 and $0.66$ above 12, so the single-pass features miss the future mostly where the scene changes.
\fashort lowers the gap at every level of RGB change, to $0.22$ and $0.50$, whereas REPA~\cite{yu2025representation} raises it to $0.63$ and $0.81$, and the drifting video branch stays close to FM, at $0.35$ and $0.70$.
As this gap is related to the distance that \fashort minimizes, we focus on where its remaining gap lies: it is more than twice as large on moving tokens as on static ones and concentrates on the moving parts of the scene in \cref{fig:supp_kv_spatial}(a).

\subsection{Action Error versus Video Quality and Alignment }
\label{sec:supp_error_alignment}
We repeat the comparison of \cref{fig:oracle}(b) and (c) with the one-step action error of \cref{fig:oracle}(a) in place of the success, as shown in \cref{fig:supp_error_metrics}.
Across the four objectives, the negated error correlates with CKNNA~\cite{huh2024platonic} at $0.90$ and with video quality at $0.02$, and success correlates with the negated error at $0.82$, with the same order of the objectives by both.